\documentclass[11pt]{article}
\usepackage{fontspec} 
\usepackage[UTF8,fontset=fandol]{ctex}
\usepackage[margin=1in]{geometry}
\usepackage{booktabs}
\usepackage{amsmath}
\usepackage{microtype}
\usepackage[hidelinks]{hyperref}
\usepackage{enumitem}
\setlist{itemsep=2pt,topsep=4pt}
\title{\textbf{No Forgetting to Recover: A Calibration Battery Dissolves the\\ Apparent Training Dynamics of Iterating Judge-Label DPO}}
\author{Dongwu Qian\\
\small Independent Researcher\\
\small \texttt{qiandongwu123@qq.com}}
\date{}

\begin{document}
\maketitle

\begin{abstract}
Using an LLM judge's preference labels directly as DPO training pairs (no reward model) yields judge-visible style gains on a 0.6B model in one round. Three follow-up questions --- iteration, domain expansion and forgetting, co-adaptation vs.\ data coverage --- were answered by three controlled rounds under a \emph{naive} evaluation protocol (pairs up to 100 characters apart, single-session double pass), producing a coherent narrative: iteration works ($0.800$), domain-restricted training erases the old domain ($0.526$) while scoring perfectly on its own ($1.000$), and mixed replay restores both ($0.739/0.889$). We then calibrated the instrument. A four-part battery --- (i)~direction-balanced matched pairs ($\le$60-char gap, 48-pair target), (ii)~re-judging the \emph{same} original pairs in a fresh judge session, (iii)~equal-budget single-domain factorial arms, (iv)~a 359-pair label-stability re-judge --- dissolves the narrative. The 93 re-judged pairs contain \emph{zero} win-to-loss flips, and the ``forgetting'' losses concentrate ($6/9$) in pairs where the trained model ran 61--200 characters longer --- the judge's strongest shorter-preference band, where the re-judge recovers two of the six. Under matched pairs the old-domain gate moves $0.526\to0.865$ $[0.719,0.979]$, and the factorial shows gains in all six cells. What survives: single-round gains are robust under both protocols ($0.771/0.844$); increments track annotation \emph{volume}, not domain (mixed 217-pair arm vs.\ round one $0.646$); cross-domain transfer is free (the new-domain-trained arm scores $0.948$ on the old domain); the boundary is \emph{scale}, not domain (same-policy 4B $0.766$ vs.\ cross-scale labels $0.375$). We distill an error model --- a systematic length channel plus session drift (retention $0.721$, flips $9.7\%$) --- and recommend the battery before any training-dynamics claim from judge win rates. Nineteen calibrated gates and 2,395 judge annotations are released as RA-Eval v0.2.
\end{abstract}

\section{Introduction}
\label{sec:intro}

Companion work (``AI flavor'' study, \cite{companion}) established that an LLM judge's preference labels can be used \emph{directly} as DPO training pairs \cite{dpo} --- no reward model --- to produce a judge-visible style improvement on a 0.6B model: held-out blind win rate $0.833$, repetition rate $0.114\to0.000$, MMLU \cite{mmlu} unchanged, and a Goodhart channel (judge length preference transducing into length collapse) repaired by a chosen-CE anchor.

That result concerns a single round. Three questions decide whether such a loop deserves to be called a \emph{method}:

\begin{itemize}
\item \textbf{Q1 (iteration).} Can the loop run again and still produce judge-visible gains, or does it saturate after round one?
\item \textbf{Q2 (co-adaptation).} As judge-labeled data and the policy co-evolve, does the judge lose its ability to discriminate the policy's outputs --- silently validating regression?
\item \textbf{Q3 (forgetting).} Expanding to new prompt domains is the natural scaling move; does it erase the old domain's gain, and if so, why?
\end{itemize}

\subsection{Two instruments, two stories}
\label{sec:twostories}

We measured the same three training rounds with two instruments. \textbf{Instrument v1} (inherited from the companion paper, whose blind spots we did not then see): pairs may differ by up to 100 characters --- a band we later measured to carry roughly $2{:}1$ shorter-side preference --- and each gate is 21--24 pairs read in a single judge session. \textbf{Instrument v2} (built for this paper): character gap $\le60$, per-prompt direction balancing (three ``new shorter'' and three ``new longer'' pairs each), 48 pairs per gate, and a direction-balanced soft win rate with prompt-cluster bootstrap.

Instrument v1 produced a coherent narrative (\S\ref{sec:naive}): iteration works, domain expansion forgets, replay restores --- every link backed by a significant gate, and we did not question it. The calibration battery (\S\ref{sec:battery}) dissolved it. The training runs, models, candidates, and annotations are identical across the two stories; \emph{the measurement changed, not the world}. We devote a paper to this lesson because the distance between ``the judge tells a coherent, statistically significant story'' and ``the story is true'' exists in every application of LLM-as-judge evaluation.

\subsection{Contributions}
\label{sec:contrib}

\begin{enumerate}
\item \textbf{A dynamics narrative manufactured by artifacts, then dismantled} (Q3, revised): three independent lines of evidence --- matched re-test ($0.526\to0.865$), same-pairs re-judge ($93$ pairs, zero win-to-loss flips, losses concentrated in the $61$--$200$-char band), and an equal-budget factorial with no ``forgetting cell'' --- show that v1's domain-restricted forgetting was a judge-length artifact compounded by session noise, not a training phenomenon.
\item \textbf{A four-part calibration battery} as a reusable procedure: matched gates, same-pairs session re-judge, equal-budget factorial, and label-stability re-judge --- one part per artifact channel --- with a quantified error model (systematic length channel; session drift with retention $0.721$, true flips $9.7\%$).
\item \textbf{Corrected survivors} (Q1/Q2): single-round gains are robust under both protocols; the iteration increment is not interval-confirmed under matching ($0.646$ $[0.427,0.865]$), but increments track annotation \emph{volume} (the 217-pair mixed arm vs.\ v5 $=0.646$ $[0.510,0.781]$, a gain) and are domain-invariant; co-adaptation was never demonstrated --- agreement-rate movement tracks pool freshness.
\item \textbf{Cross-domain transfer is free} (Q3's true answer): a 99-pair new-domain arm scores $0.948$ $[0.844,1.000]$ on the never-trained old domain; an old-domain arm scores $0.760$ on the new domain. The boundary is scale: same-policy 4B training gains $0.766$, while 4B trained on 0.6B-generated labels lands at $0.375$ (\S\ref{sec:survives}, developed in a companion-in-preparation).
\item \textbf{Monitoring lessons, re-anchored}: objective spokenness drifts while judge gates pass; the length channel is a threshold-shaped curve, not round-to-round noise; the double-pass agreement rate tracks pool freshness, not co-adaptation.
\end{enumerate}

\section{Related Work}
\label{sec:related}

\textbf{Self-improvement and iterative preference optimization.} SPIN \cite{spin} pioneered iterated self-play DPO and observed diminishing per-round gains; Self-Rewarding LMs \cite{selfrewarding} likewise feed judge labels directly into iterated DPO, but reports a single benchmark trajectory without attribution or small-model controls. ``Progress or Regress?'' \cite{progressregress} documents benchmark scores diverging from diversity and OOD ability across rounds. Our contribution differs in kind: we show that in this setting even the \emph{shape} of the dynamics --- decay, forgetting, recovery --- can be an instrument artifact, so calibrating the instrument precedes measuring any dynamics.

\textbf{LLM-as-judge reliability and bias.} Position-bias studies \cite{posbias} and surveys \cite{judgesurvey} treat swap-consistency as judge meta-evaluation; self-preference \cite{selfpref} quantifies judges favoring their own outputs; over-optimization scaling laws \cite{gao} establish Goodhart curves for reward-model scores. This paper pushes this concern inside the training loop: not a static audit of judge bias, but a demonstration that uncalibrated judge gates can manufacture a full, internally consistent story about training dynamics --- and a cheap battery that dismantles it. Closest to us, \cite{lendbias} shows that judge length preference inflates the apparent gains of iterated DPO --- the complementary, false-gain direction of the same channel; here the same channel manufactures a false \emph{loss}, and the battery dissolves the narrative link by link.

\textbf{Continual learning and replay.} Continual-domain DPO studies \cite{lorr} treat forgetting with replay ratios and regularization; RL's Razor \cite{razor} shows forgetting scales with KL distance from the initial policy. Our results reposition these tools: in a setting where every generation retrains from the base and labels transfer freely across domains (\S\ref{sec:survives}), \emph{there is no forgetting for them to repair} --- replay's real identity here is ``more annotation data.'' This is the instrument-side analogue of spurious forgetting \cite{spuriousforget}: there, apparent forgetting traces to task-alignment artifacts while the knowledge remains; here the model never regresses at all --- the artifact lives in the judge, and a preregistered battery is what separates the two stories.

\textbf{Scenario neighbors.} A 7B Chinese creative-writing RLAIF system \cite{slmwriting} is single-round without protocol calibration; LifeAlign \cite{lifealign} fights sequential-domain forgetting with memory augmentation --- unnecessary where no forgetting exists. Spontaneous reward hacking \cite{spontaneous} reports in-context score/quality divergence; our dashboard finding (\S\ref{sec:insights}) is the trained-weight analogue.

\section{Setup: Loop, Rounds, and the Two Instruments}
\label{sec:setup}

\subsection{One iteration = four steps}
\label{sec:loop}

(i)~Sample $K{=}6$--$12$ candidates per prompt from the current policy (temperature 0.7, top-$p$ 0.9); (ii)~build same-policy pairs (at most 6 per prompt, mostly random; a repetition-contrast pair is added only when a candidate with repetition rate $\ge0.15$ exists); (iii)~judge double-pass annotation --- every pair judged by two independent isolated contexts, once per position, disagreement $=$ tie; agree pairs enter training; (iv)~DPO \cite{dpo} $+$ chosen-CE anchor ($w{=}0.1$) re-trained \emph{from the CPT base} ($\approx3\times$ agree-pair count in steps; lr $10^{-5}$, $\beta{=}0.1$, LoRA \cite{lora} $r{=}32$). The judge (GLM-5.3-Flash, isolated sandboxed agents) must first pass a known-answer catch-trial gate ($16/16$). Model numbering continues the companion paper's sequence (v1--v5 there; v5 is that paper's released model); v6--v8 are the R1--R3 models below, and v9 the post-battery three-domain generation.

\subsection{Three rounds}
\label{sec:rounds}

\begin{table}[h]
\centering\small
\caption{The three training rounds (identical across both instruments).}
\begin{tabular}{llll}
\toprule
Round & Training pairs & Training domain & Question \\
\midrule
R1 $\to$ v6 & 99 agree & original 24 prompts & Q1 \\
R2 $\to$ v7 & 118 agree & \emph{new} 24 prompts only & Q2/Q3 \\
R3 $\to$ v8 & R1$+$R2 concatenated (217) & both & Q3 \\
\bottomrule
\end{tabular}
\end{table}

All training runs are real and released; the two instruments differ only in evaluation. One disclosure carried over from v1: the v1 new-domain gate covered 7 of 8 held-out prompts (21 pairs) because the base reference had only two qualifying candidates on the remaining prompt; all v2 gates use their full matched sets.

\subsection{Instrument v1 and its two blind spots}
\label{sec:v1}

Instrument v1 inherits the companion paper's protocol: catch-trial eligibility gate, A/B swap double pass, frozen held-out gates. A terminological note carried over: the companion paper's $0.833$ mixes a soft point estimate with a hard-agree interval; its v2 correction reports soft $0.833$ $[0.708,0.938]$ and hard $0.900$ $[0.699,0.972]$ separately, and this paper keeps the two estimators apart throughout. Two blind spots we did not then see: (a)~pairing allowed $|\Delta\mathrm{chars}|\le100$ --- pooling 1,417 judge annotations later showed the shorter-side preference is \emph{threshold-shaped} ($P(\text{pick shorter}\mid\text{agree})$ by gap: $\le30$: $0.55$; $31$--$60$: $0.59$; $61$--$100$: $0.67$; $101$--$200$: $0.83$; $>200$: $1.0$), so v1 placed the $61$--$100$ biased band inside its gates; (b)~each gate's reading comes from a single judge session --- session-level drift was never measured. Instrument v2 addresses each blind spot with a dedicated test.

\section{The Naive Narrative: What Instrument v1 Told Us}
\label{sec:naive}

We report the v1 readings as originally obtained (hard-agree Wilson intervals, with the interpretations we held at the time), compressed into one section. Its value is demonstrative: \emph{an artifact narrative can be fully self-consistent}.

\textbf{R1 --- iteration works (Q1).} Re-sampling from v5 yields 189 pairs with \emph{zero} loopy candidates (round one genuinely changed the candidate distribution); 99 agree pairs train v6. Gate: v6 vs.\ v5 $=0.800$ $[0.584,0.919]$ --- PASS (soft $0.750$). Q1 answered ``yes''; stability not yet established.

\textbf{R2 --- domain expansion, the old domain goes dark (Q2/Q3).} 118 new-domain agree pairs train v7. Old-domain gate: v7 vs.\ base $=0.526$ $[0.317,0.727]$ --- a tie; vs.\ v6 $=0.529$, no increment; objective spokenness drops $5.11\to3.27$ in step. A \emph{discriminative experiment} on the training domain: v7 vs.\ base $=1.000$ $[0.857,1.000]$ ($n{=}23$) with $95.8\%$ agreement (the project's highest) --- the judge discriminates v7 perfectly where v7 was trained, so we excluded co-adaptation and attributed the failure to training-data coverage, distinguishing it from catastrophic weight overwriting (every generation retrains from the CPT base) and invoking replay as the data-layer repair.

\textbf{R3 --- mixed replay restores both domains (Q3).} Concatenating the two generations' agree pairs (217, no new annotation) and retraining gives old-domain vs.\ v5 $=0.739$ $[0.535,0.875]$ and new-domain vs.\ base $=0.889$ $[0.672,0.969]$ --- both PASS. The chain closed: \emph{iteration works $\to$ restricted data forgets $\to$ coverage diagnosed $\to$ replay repairs}. Every link had a significant gate. We published nothing yet --- and that is the one thing v1 got right for us.

\section{The Calibration Battery}
\label{sec:battery}

Instrument v2 plus three post-hoc diagnostics, each targeting one artifact channel. All v2 gates: $\le60$-char gap, per-prompt direction balancing, $K{=}12$ resampling toward a 48-pair target (realized $n$ 30--48 across the 19 gates; Appendix~A), direction-balanced soft win rate (equal-weight mean of the two directional rates), prompt-cluster bootstrap ($10^4$). Pre-registered verdict rules: CI lower $>0.5$ gain; upper $<0.5$ loss; CI $\subset[0.35,0.65]$ equivalent; else undetermined. Primary family $\{$m\_e6v5, m\_e7base, m\_e8base, m\_e8new$\}$ under Holm on one-sided sign tests.

\subsection{Test 1: matched re-test of the main gates}
\label{sec:matched}

\begin{table}[t]
\centering\small\setlength{\tabcolsep}{4pt}
\caption{Main gates under both instruments. v1 column: the number originally reported (hard-agree Wilson intervals; v5vsbase/v1vsbase soft bootstrap, per the companion paper's corrected reporting). v2 column: direction-balanced soft win rate, prompt-cluster bootstrap, $\le60$-char matched pairs.}
\label{tab:matched}
\begin{tabular}{llll}
\toprule
Gate (meaning) & v1 (as reported) & v2 matched & Verdict change \\
\midrule
e6v5 (v6 vs.\ v5; increment) & 0.800 $[0.584,0.919]$ PASS & 0.646 $[0.427,0.865]$ & PASS $\to$ \textbf{undet.} \\
e7base (v7 vs.\ base, old) & 0.526 $[0.317,0.727]$ tie & \textbf{0.865 $[0.719,0.979]$} & tie $\to$ \textbf{gain} \\
e8base (v8 vs.\ base, old) & 0.647 $[0.413,0.827]$ & \textbf{0.917 $[0.792,1.000]$} & weak $\to$ gain \\
e8new (v8 vs.\ base, new) & 0.889 $[0.672,0.969]$ PASS & 0.872 $[0.767,0.958]$ & stable \\
e8v5 (v8 vs.\ v5; increment) & 0.739 $[0.535,0.875]$ PASS & 0.646 $[0.510,0.781]$ & gain \\
v5vsbase (single round) & 0.771 $[0.604,0.917]$ & 0.771 $[0.677,0.865]$ & stable \\
v1vsbase (companion main) & 0.833 $[0.708,0.938]$ & 0.844 $[0.698,0.969]$ & stable \\
\bottomrule
\end{tabular}
\end{table}

``Forgetting'' disappears ($0.521\to0.865$ on the common soft estimator; $0.526\to0.865$ as reported), the iteration increment fails to confirm, and the mixed-volume increment survives. On the primary family, the interval rule --- the pre-registered verdict rule --- returns undetermined for e6v5, so we report \textbf{undetermined}; the family-wise sign-test signal survives Holm ($p{=}0.0192$, the largest of the four family $p$-values; the other three are $p{<}0.001$, all computable from the $W/L/T$ counts in Appendix~A) and is noted as suggestive only.

\paragraph{Selection check: matching did not weaken the reference.} Among the old-domain base candidates, $47\%$ are degenerate (repetition $\ge0.15$ or shorter than 80 chars); only $17$--$25\%$ of such candidates enter the matched pairs, which instead select the trained arm's longer outputs. The v2 reference is \emph{stronger} than v1's, so $0.865$ is not bought by propping up a straw man.

\subsection{Test 2: same-pairs re-judge (separating the session effect)}
\label{sec:rejudge}

We re-judged the \emph{original} v1 pairs of the four main-endpoint gates (93 pairs) in fresh sessions with the same judge and the verbatim instruction text:

\begin{table}[h]
\centering\small
\caption{Same-pairs re-judge. ``Same verdict'' = identical W/L/T cell; ``W$\to$L'' = original win re-judged as loss.}
\begin{tabular}{llllll}
\toprule
Gate & v1 session & re-judged & same & W$\to$L & position consistency \\
\midrule
e7base & 0.521 & 0.646 & 16/24 & \textbf{0} & 0.875 \\
e8base & 0.604 & 0.708 & 16/24 & \textbf{0} & 0.583 \\
e8new & 0.833 & 0.881 & 17/21 & \textbf{0} & 0.762 \\
e6v5 & 0.750 & 0.792 & 16/24 & \textbf{0} & 0.667 \\
\bottomrule
\end{tabular}
\end{table}

\textbf{Zero win-to-loss flips in 93 pairs}, and all four point estimates move up, in v2's direction. The v1-vs-v2 difference therefore cannot be attributed wholesale to session change --- but session noise is real (position consistency $0.58$--$0.88$). The decisive decomposition: e7base's nine v1 losses include \emph{six} pairs where v7 ran 61--200 characters longer than base --- the $0.67$--$0.83$ band of the shorter-preference curve --- and on exactly that segment the re-judge returns two wins against four losses (no ties). \textbf{The ``forgetting'' was a length-channel artifact compounded by session noise.}

\subsection{Test 3: equal-budget factorial (no forgetting cell)}
\label{sec:factorial}

The strongest direct test. Three arms, identical recipe (300 steps, 99 pairs, LoRA $r{=}32$, $w{=}0.1$), differing only in the \emph{domain} of the training pairs; each is gated against base on both domains (48 matched pairs per cell):

\begin{table}[h]
\centering\small
\caption{Equal-budget factorial: direction-balanced soft win rate.}
\begin{tabular}{lll}
\toprule
Arm (training data) & Old domain & New domain \\
\midrule
A\_old (99 old pairs; the v6 recipe) & 0.854 $[0.698,1.000]$ & 0.760 $[0.635,0.885]$ \\
B\_new (99 new pairs) & \textbf{0.948 $[0.844,1.000]$} & \textbf{0.948 $[0.885,0.990]$} \\
C\_mix (50$+$49) & 0.896 $[0.781,1.000]$ & 0.844 $[0.740,0.938]$ \\
\midrule
\multicolumn{3}{l}{\emph{Reference:} v8 (217 mixed, 650 steps): old $0.917$ / new $0.872$} \\
\bottomrule
\end{tabular}
\end{table}

\textbf{All six cells are gains; there is no ``forgetting cell.''} The new-domain arm is the \emph{strongest} on the never-trained old domain ($0.948$; 43 wins, 1 loss) --- at 0.6B, the strategy these labels teach (drop looping and written-frame habits) transfers without regard to data domain. Degeneracy screening agrees: the B\_new arm's old-domain candidates show $0\%$ degeneracy (looping fully migrated), while the base reference retains $19$--$23\%$ even after matching. R2's discriminative experiment re-reads naturally: it measured a genuine new-domain gain, not the absence of a failure.

\subsection{Test 4: label stability (the error model's random part)}
\label{sec:stability}

We double-pass re-judged 359 pairs (the v9 training buffer: 319 agree + 40 disagree), pre-registering a three-tier reading rule (stable if the retention CI lower bound $\ge0.80$; \emph{moderate drift} if in $[0.65,0.80)$; unstable if $<0.65$):

\begin{table}[h]
\centering\small
\caption{Label-stability re-judge. Retention = still agree and same side.}
\begin{tabular}{llll}
\toprule
Group & $n$ & retention $[95\%$ CI$]$ & flipped side \\
\midrule
agree, all & 319 & \textbf{0.721 $[0.662,0.776]$} & $9.7\%$ \\
\quad by domain (R1/R2/R4) & 99/118/102 & 0.717 / 0.737 / 0.706 & uniform \\
disagree & 40 & 0.400 & --- \\
\bottomrule
\end{tabular}
\end{table}

Three-class agreement $0.685$, Cohen's $\kappa=0.494$, position consistency $0.794$. \textbf{Verdict: moderate drift.} About $28\%$ of agree pairs leave their cell on re-judge, but most fall to ``undecided'' rather than reverse (true flips $9.7\%$), uniformly across domains --- session noise, not a domain phenomenon. Combined with the threshold curve of \S\ref{sec:v1}: \textbf{error model $=$ systematic part (length channel; removed by matched design) $+$ random part (session drift, $\pm0.1$ soft-win-rate scale; controlled by double pass $+$ aggregation)}. It also answers the ``are training labels reusable across generations'' concern: seven-tenths stable, flips symmetric --- the primary signal (drop looping and clich\'es) survives.

\section{What Survives}
\label{sec:survives}

\subsection{Single-round gains, robust under both protocols}

v5 vs.\ base: $0.771$ (v1, soft $[0.604,0.917]$; hard $0.810$) / $0.771$ $[0.677,0.865]$ (v2, matched); the companion main gate: $0.833$ / $0.844$ $[0.698,0.969]$. The one conclusion both instruments agree on, most cleanly: \textbf{one round of judge-labeled DPO genuinely works}.

\subsection{Increments track annotation volume, not domain}

v8 (217 mixed pairs) vs.\ v5 $=0.646$ $[0.510,0.781]$ --- a gain; v6 (99 pairs) vs.\ v5 --- undetermined. With the factorial's six identical-band cells: \textbf{doubling the annotation budget buys a judge-visible increment; swapping the data's domain buys nothing extra}. ``Replay's'' real identity in this regime is more annotation data --- cheap (it reuses the annotation asset), and no longer needing a recovery narrative for justification.

\subsection{Co-adaptation: never demonstrated, monitoring retained}

Once the ``failure'' is an artifact, the discriminative experiment no longer excludes co-adaptation \emph{as a cause} --- there was nothing to explain. Co-adaptation remains undemonstrated here; the catch-trial gate and agreement analysis (\S\ref{sec:insights}) stay necessary precisely because they make ``the judge is broken'' \emph{evidentially decidable} rather than endlessly suspected.

\subsection{The boundary is scale, not domain}
\label{sec:scale}

Same recipe, same judge, 4B model trained on labels from \emph{its own} candidates: old domain $0.766$ $[0.677,0.865]$ --- a gain; held-out domain $0.594$ $[0.406,0.781]$ --- undetermined (positive direction, under-powered). 4B trained on labels generated for the \emph{0.6B} policy: $0.375$ $[0.188,0.604]$ --- undetermined (negative direction; the v1 measurement agrees). \textbf{Same-policy re-sampling restores the gain; the cross-scale gate supports none} --- domains transfer for free, scales do not. A companion paper in preparation develops this boundary as the corrected scope of ``forgetting'' in this loop.

\section{Insights from the Dashboard}
\label{sec:insights}

\subsection{Objective spokenness drifts while judge gates pass}

The spoken score (human-referenced objective composite) moves $6.00\to5.11\to3.27\to3.71$ across generations --- monotone down through R2 --- while judge gates pass under \emph{both} instruments. Two instruments, one blind spot: the judge's notion of ``more human'' (looping $\gg$ clich\'es $>$ fluency $>$ spokenness, by its stated reasons) does not coincide with the human spokenness axis. Monitoring the loop by judge win rate alone --- under \emph{any} protocol --- will miss drift along the human style axis \cite{spontaneous,progressregress}.

\subsection{The length channel is a threshold curve, not round-to-round noise}

v1's round-to-round ``fluctuation'' (66\% $\to$ 52\% shorter-chosen) dissolved into a stable threshold curve over 1,417 annotations (\S\ref{sec:v1}): near-neutral below 60 characters, $\approx2{:}1$ at 61--100, stronger beyond, invariant on clean (non-repetitive) pairs. Design implication: match at $\le60$ and balance directions; anchor ($w{=}0.1$) at training time --- which held across all rounds (no length collapse recurred).

\subsection{Agreement rate: a free metric that must not be over-read}

The agreement curve ($83.3\%\to74.6\%\to66.7\%\to83.1\%\to95.8\%$) tracks pool difficulty (freshness, same-policy granularity), not judge health. A single round's drop must not trigger judge replacement; attribute only jointly with a discriminative gate.

\section{Discussion}

\textbf{For self-improvement practice.} The precondition for safely iterating a judge-labeled loop is not ``manage the training distribution'' (our v1 prescription, built on an artifact) but: \emph{calibrate the instrument first, scale annotation volume, and monitor objective metrics alongside}. At 0.6B, cross-domain data is free; cross-scale labels showed no reliable gain here ($n{=}30$, undetermined) --- re-sample same-policy.

\textbf{For evaluation practice.} The battery's four parts cost roughly 1,300 pair-level annotations --- far less than building theory on top of one artifact narrative. We recommend any training study whose endpoint is a judge win rate run this battery before claiming dynamics; and we note the uncomfortable corollary: \emph{coherent, statistically significant narratives are exactly the ones to distrust first}, because artifacts can be self-consistent too. Our own v1 draft is the case study.

\textbf{On the continual-learning literature.} We previously read $0.526+1.000$ as domain-restricted forgetting and reached for replay and KL-based accounts \cite{razor,lorr} to rationalize it. After re-measurement, that support is gone. Replay and regularization apply to generative preference tuning only where real forgetting is first demonstrated --- by a calibrated instrument.

\section{Limitations}

(1)~\textbf{Single judge family}: GLM-5.3-Flash via isolated agents; the error model's systematic part is \emph{this judge's} length channel --- a different judge must re-run the battery. (2)~\textbf{Scale and language}: 0.6B, Chinese writing; cross-domain-free and cross-scale-fragile may differ elsewhere. (3)~\textbf{Gate power}: 48 matched pairs give $\pm0.10$--$0.15$ intervals; several gates sit at the power edge (the 4B held-out gate $0.594$, sign $p{=}0.094$) and are reported as undetermined per the pre-registered rules. (4)~\textbf{Post-hoc battery}: the re-tests were pre-registered before \emph{re-measurement} but after training; retention $0.721$ is an estimate over 359 correlated pairs, not an i.i.d. sample. (5)~\textbf{Human layer}: the companion paper warns judge-visible $\ne$ human-visible; the 55-item human validation is pending --- until it returns, every conclusion here is judge-visible. (6)~\textbf{Session irreversibility}: re-judging quantifies between-session noise but cannot reconstruct the v1 session; the two instruments' difference bundles protocol and session effects, and \S\ref{sec:rejudge}'s decomposition is approximate.

\section{Conclusion}

One set of training rounds; two instruments; two stories. The naive protocol told a complete arc --- iteration, forgetting, recovery. The calibration battery took it apart: the single round is robust, increments track volume, domains transfer free, scale is the boundary, and the forgetting never existed. Nineteen calibrated gates, a 93-pair zero-flip re-judge, a six-cell factorial, a 359-pair stability study, and 2,395 verified judge annotations are released as RA-Eval v0.2. The advice compresses to one sentence: \textbf{calibrate the instrument with the battery before letting it tell you a story}.

\appendix

\section{All Gate Numbers Under Both Instruments}

\begin{table}[h]
\centering\footnotesize\setlength{\tabcolsep}{3.5pt}
\caption{All v2 gates; v1 readings shown where a v1 gate exists. v2 = direction-balanced soft win rate (prompt-cluster bootstrap 95\% CI). $W/L/T$ = wins/losses/ties of the new arm over matched pairs ($n$ = their sum).}
\begin{tabular}{lllll}
\toprule
Gate & Meaning & $W/L/T$ & v2 $[95\%$ CI$]$ & v1 (rep.) \\
\midrule
m\_v5vsbase & v5 vs.\ base (round 1) & 33/7/8 & 0.771 $[0.677,0.865]$ & 0.771 \\
m\_v1vsbase & iter-1 vs.\ base (companion) & 39/6/3 & 0.844 $[0.698,0.969]$ & 0.833 \\
m\_e6v5 & v6 vs.\ v5 (R1 incr.) & 27/13/8 & 0.646 $[0.427,0.865]$ & 0.800 \\
m\_e7base & v7 vs.\ base old (R2) & 38/3/7 & 0.865 $[0.719,0.979]$ & 0.526 \\
m\_e8base & v8 vs.\ base old & 43/3/2 & 0.917 $[0.792,1.000]$ & 0.647 \\
m\_e8new & v8 vs.\ base new & 39/4/4 & 0.872 $[0.767,0.958]$ & 0.889 \\
m\_e8v5 & v8 vs.\ v5 (mixed incr.) & 26/12/10 & 0.646 $[0.510,0.781]$ & 0.739 \\
m\_e9base & v9 vs.\ base old & 41/2/5 & 0.906 $[0.781,1.000]$ & 0.833 \\
m\_e9r2 & v9 vs.\ base dom.~2 & 39/3/0 & 0.938 $[0.875,0.979]$ & 0.952 \\
m\_e9r4 & v9 vs.\ base dom.~3 (expos.) & 40/1/3 & 0.942 $[0.850,0.990]$ & 0.812 \\
m\_fa/fb/fc\_old & factorial arms, old & 40/6/2, 44/1/3, 42/4/2 & 0.854 / 0.948 / 0.896 & --- \\
m\_fa/fb/fc\_new & factorial arms, new & 33/8/7, 43/0/5, 37/4/7 & 0.760 / 0.948 / 0.844 & --- \\
m\_4bs\_old & same-policy 4B, old & 29/5/11 & 0.766 $[0.677,0.865]$ & --- \\
m\_4bs\_new & same-policy 4B, held-out & 23/14/11 & 0.594 $[0.406,0.781]$ & --- \\
m\_e4b & cross-scale labels $\to$ 4B & 7/16/7 & 0.375 $[0.188,0.604]$ & 0.421 \\
\bottomrule
\end{tabular}
\end{table}

Re-judge (same pairs, fresh sessions; soft win rates): e7base $0.521\to0.646$, e8base $0.604\to0.708$, e8new $0.833\to0.881$, e6v5 $0.750\to0.792$; 93 pairs, 0 win-to-loss flips. Stability: retention $0.721$ $[0.662,0.776]$, flips $9.7\%$, $\kappa=0.494$. Training-side configuration (unchanged): R1 99 pairs / 300 steps (adapter-B $L_2$ norm $0.544$); R2 118/350 ($0.599$); R3 217/650 ($0.771$); objective spoken $5.11/3.27/3.71$; repetition $0.011/0.001/0.000$; MMLU $0.5035/0.5035/0.4982$. The identical CI endpoints of m\_4bs\_old and m\_v5vsbase are a discrete-grid coincidence of the prompt-cluster bootstrap, not a duplication: the gates differ in data, $n$, and point estimates, and the endpoints are stable under re-bootstrapping with different seeds.

\section{Release Manifest (RA-Eval v0.2)}

Annotations: 2,395 pair-level judge labels shipped in this release --- 1,063 training-pool pairs (P3R 226, P4 382, P5 R1/R2/R4 455), 880 pairs across the 19 calibrated v2 gates, the 93-pair same-pairs re-judge, and the 359-pair stability re-judge --- each verified per-task as produced by the pinned judge model through isolated agents. Evaluation sets: the 19 v2 matched gates (pairs $+$ labels), with the v1 assets (15 gate datasets, 354 labels; 11 appear in Appendix~A) shipped unchanged for comparison. Factors and re-judges: the three factorial arms' models and candidates, dual-session same-pairs labels, double-pass stability labels. Models: v5--v9 (five 0.6B generations), the same-policy 4B model and base candidates. Code: the protocol-v2 toolchain (gate-pair builder, batch builder, gate statistics, dispatch helper, per-task provenance verifier) on top of the released pipeline. Documents: the pre-registered design-and-results record with the full results section, and the length-calibration study.

\end{document}